\pdfoutput=1 % Use pdfLaTeX for arXiv.
\documentclass[letterpaper]{article}
\let\appendixaddcontentsline\addcontentsline
\usepackage{aaai2027}
\usepackage[hyphens]{url}
\usepackage{graphicx}
\usepackage{natbib}
\usepackage{caption}
\usepackage{amsmath,amssymb}
\usepackage{bm}
\usepackage{booktabs}
\usepackage{algorithm}
\usepackage{algorithmic}
\usepackage{placeins}

\graphicspath{{Figures/}}
\newcommand{\method}{I-HWM}
\newcommand{\vect}[1]{\bm{#1}}
\newcommand{\sg}{\operatorname{sg}}

\title{I-HWM: Identifiable Phase Space for Hamiltonian World Models}
\author{
  Boyao Yang\textsuperscript{\rm 1},
  Jin Li\textsuperscript{\rm 1},
  Sen Cui\textsuperscript{\rm 1,2,3}\corresponding\footnote{Project leader.},
  Changshui Zhang\textsuperscript{\rm 1,2,3}\corresponding
}
\affiliations{
  \textsuperscript{\rm 1}Department of Automation, Tsinghua University\\
  \textsuperscript{\rm 2}Beijing National Research Center for Information Science and Technology, Tsinghua University\\
  \textsuperscript{\rm 3}Institute for Artificial Intelligence, Tsinghua University\\
  \{cuis, zcs\}@tsinghua.edu.cn
}

\begin{document}
\maketitle

\begin{abstract}
World models learn latent coordinates for prediction and control, whereas
canonical Hamiltonian dynamics require position and momentum coordinates.
Rotations, mixtures, and rescalings can preserve predictions while changing
the Hamiltonian operator in the learned coordinates. Chart contraction and
unobserved dynamics can also lower geometric losses without improving the
physical vector field. We introduce an identifiable Hamiltonian world model
(\method{}) that anchors an exact-dimensional phase chart to observed
configuration and velocity. It defines momentum through a positive-definite
metric, fits a one-step port-Hamiltonian transition, and calibrates predicted
velocity during training. Experiments on linear and nonlinear systems recover
the physical vector field after coordinate identification. Across DreamSAC,
TD-MPC2, and GIT-STORM, \method{} improves return or motion prediction while
using the native world-model representations. These architectures span latent
imagination, model-predictive control, and Transformer-based visual dynamics,
showing that the approach transfers across world models. Our code is available at
\url{https://github.com/Stellaris167/I-HWM}.
\end{abstract}
\section{Introduction}

World models compress observations into a state that can be advanced under
different actions. The coordinates of this state are learned for prediction and
control, without a prescribed mechanical interpretation
\citep{hafner2019planet,hafner2020dreamer,hafner2023dreamerv3,
hansen2022tdmpc,hansen2024tdmpc2}. Hamiltonian neural networks offer a more
specific inductive bias in which a scalar energy generates motion through
derivatives with respect to position and momentum \citep{greydanus2019hamiltonian,
zhong2020symplectic,toth2020hgn}. This bias is attractive for long-horizon world
models because it constrains one vector field across transitions.

\begin{figure*}[t]
 \centering
 \includegraphics[width=0.97\textwidth]{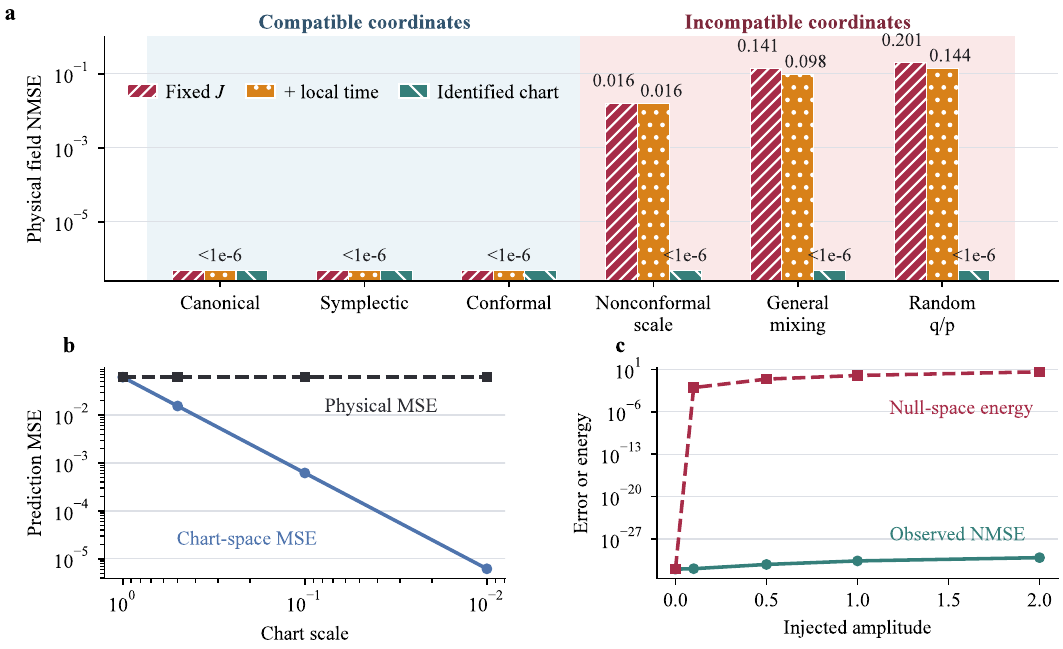}
 \caption{Analysis of an unidentified Hamiltonian chart. (a) Dynamics with a
 fixed canonical operator can fail outside compatible coordinate families. Numbers report
 physical-coordinate NMSE, with values below \(10^{-6}\) shown at the display
 floor. (b) Coordinate contraction lowers chart error without improving
 physical error. (c) A low-dimensional readout cannot observe field energy in
 its null space.}
 \label{fig:identifiability}
\end{figure*}

The constraint, however, is defined relative to a phase-space chart. A learned
state can rotate, mix, or rescale its coordinates while preserving the
predictions used by an expressive decoder. A fixed canonical operator is not
invariant to these transformations. Dividing an arbitrary latent state into two
blocks and naming them position and momentum therefore does not establish a
Hamiltonian representation. Figure~\ref{fig:identifiability} analyzes how
chart contraction lowers latent MSE without lowering physical error and how a
low-dimensional probe misses dynamics in its null space.

We study this coordinate problem in world models and develop an identifiable
Hamiltonian world model (\method{}). The method extracts an exact-dimensional
phase chart tied to observable configuration and velocity, represents momentum
through a positive-definite kinetic metric, and places actions in a control port.
A positive local clock calibrates predicted velocity against observed velocity
during training, while a one-step field objective fits the replay transition. The
remaining stochastic state stays
unrestricted and continues to support reconstruction, reward prediction, and
control.

\textbf{Our contributions are threefold.}\par
\noindent\quad\textbf{(1) Coordinate analysis.} We identify and analyze the
coordinate ambiguity in Hamiltonian world models, characterize the transformations
that preserve a fixed canonical model class, and show how chart contraction and
readout-null dynamics can conceal physical errors.\par
\noindent\quad\textbf{(2) I-HWM formulation and implementation.} We formalize
and implement \method{} to resolve this ambiguity through an observable phase
chart, metric-dual momentum, one-step port-Hamiltonian prediction, and local-time
velocity calibration.\par
\noindent\quad\textbf{(3) Evaluation across systems and architectures.} We
demonstrate the effectiveness of \method{} on linear and nonlinear systems and
in DreamSAC, TD-MPC2, and GIT-STORM, covering latent imagination, trajectory
optimization, and categorical Transformer learning.\par

\section{Related Work}

\subsection{Hamiltonian Learning}
Energy-based dynamics impose differential structure on a learned vector field.
Hamiltonian neural networks generate autonomous motion from a scalar energy,
Symplectic ODE-Net incorporates control, and Hamiltonian generative networks
learn energy-organized dynamics from images
\citep{greydanus2019hamiltonian,zhong2020symplectic,toth2020hgn}.
Symplectic recurrent training and explicit mechanical constraints improve
integration and sample efficiency, while also showing that the coordinate
system can change the difficulty of the learning problem
\citep{chen2020srnn,lutter2019delan,finzi2020constraints}. Coordinate-aware image models and
physics-constrained autoencoders further tie latent states to interpretable
mechanical variables \citep{zhong2020lagrangianimages,yang2022physics}.
Action-conditioned Hamiltonian generative networks place policy actions in
learned external-force channels for model-based control
\citep{troch2025achgn}. These methods establish useful mechanical biases. We ask whether the learned
state supplies the phase chart those biases assume.

Port-Hamiltonian networks add actuation and dissipation to the energy--work
decomposition, and later work studies composition and global stability
\citep{desai2021port,neary2023compositional,roth2025stablephnn}. Velocity-inferred
HNNs recover momentum through an invertible \(p=M(q)v\) relation, while PHAST
studies position-only forecasting with physical anchors
\citep{xu2025velocity,bhardwaj2026phast}.

Learning Hamiltonian dynamics outside canonical coordinates is an established
problem. Generalized HNNs learn a map from observed coordinates to a canonical
chart, Poisson neural networks combine a learned coordinate transform with an
extended symplectic map, and Neural Symplectic Form learns the symplectic
structure in general coordinates
\citep{choudhary2021forecasting,jin2023poisson,chen2021neural}. SyMetric asks
whether a visual representation supports Hamiltonian dynamics
\citep{higgins2021symetric}. These studies treat the observed state as the state
of the physical system and learn either its chart or its geometric operator.
A world-model state poses a different assignment problem because it is learned
for prediction and control, can contain stochastic and reward-related information,
and is unchanged in function under many latent reparameterizations. The
contribution here is to select an exact-dimensional phase chart inside
that larger state, anchor it to observable motion, and preserve the rest of the
world-model representation.
Prior methods transform a complete observed state. Here the model must also
choose which degrees of freedom carry \(q\) and \(p\). Observable configuration
and velocity make that choice testable, while the base state retains information
with no assigned mechanical role.

\subsection{World Models for Control}
World models learn a compact predictive state for planning or policy
optimization. PlaNet introduced recurrent latent dynamics for planning, Dreamer
optimized behavior through latent imagination, and TD-MPC coupled temporal-
difference learning with model-predictive control
\citep{hafner2019planet,hafner2020dreamer,hafner2023dreamerv3,
hansen2022tdmpc,hansen2024tdmpc2}. Their objectives reward prediction and
decision quality, leaving many invertible latent reparameterizations equivalent.
Mechanical coordinate roles therefore do not follow from control performance
alone. GIT-STORM models categorical image tokens with Transformer dynamics and
trains an actor--critic through imagined trajectories \citep{meo2024gitstorm}.
DreamSAC places a Hamiltonian model inside a latent-imagination agent and uses
it for symmetry-driven exploration \citep{tang2026dreamsac}, while HaM-World
separates configuration, momentum, and context in a planner-facing transition
\citep{tang2026hamworld}. Cui and Ma formulate Hamiltonian world models as a
perspective on generative world modeling, combining latent phase-space dynamics
with control, dissipation, and residual terms
\citep{cui2026physicallynative}. These and more recent works span recurrent, planning-oriented, and
categorical Transformer dynamics \citep{chen2026structuredhwm,wang2026moshwm,huang2026hamiformer}. Our analysis addresses the phase-coordinate
assignment that a Hamiltonian field requires.

\subsection{Latent Coordinate Identification}
Flexible latent objectives identify equivalence classes of representations, not
unique factors. In particular, reconstruction and prediction can be preserved
under transformations that change the meaning of individual coordinates
\citep{locatello2019challenging}. Nonlinear ICA obtains stronger
identifiability by adding temporal dependence, auxiliary variables, or a
conditional exponential-family model
\citep{hyvarinen2017temporal,hyvarinen2019auxiliary,khemakhem2020ivae}.
Contrastive objectives can recover a generative representation under related
distributional assumptions \citep{zimmermann2021contrastive}. These results
identify variables only up to their stated equivalence classes. For mechanics,
that residual ambiguity matters because mixing configuration and momentum
changes the canonical operator while leaving decoded predictions intact.
IFactor identifies world-model blocks by their action and reward roles
\citep{liu2023ifactor}, whereas our target is the phase chart within a
dynamical block. We use
observed configuration and velocity to select a \(d+d\)-dimensional chart,
identify momentum relative to an SPD metric.

\section{Preliminaries}

Let \(\vect z=(\vect q,\vect p)\in\mathbb R^{2d}\) and
\(J=[\begin{smallmatrix}0&I\\-I&0\end{smallmatrix}]\). Canonical Hamiltonian
dynamics satisfy \(\dot{\vect z}=J\nabla H(\vect z)\). Under an invertible
linear chart \(\vect y=T\vect z\), the same physical field becomes
\begin{equation}
 \dot{\vect y}=TJT^\top\nabla_{\vect y}\widetilde H(\vect y),
 \qquad \widetilde H(\vect y)=H(T^{-1}\vect y).
 \label{eq:transformed-flow}
\end{equation}
A fixed \(J\) in the new coordinates therefore changes the model class unless
the chart preserves the operator up to a scalar.

\paragraph{Proposition 1.}
Every canonical Hamiltonian field remains representable with a fixed \(J\) after
\(\vect y=T\vect z\) if and only if
\begin{equation}
 TJT^\top=cJ \quad\text{for some }c\ne0.
 \label{eq:conformal-symplectic}
\end{equation}
Sufficiency follows by rescaling the transformed Hamiltonian. For necessity,
requiring \(-JTJT^\top\nabla\widetilde H\) to be a gradient for every
\(\widetilde H\) forces its multiplier to commute with every symmetric Hessian
and hence to be a scalar identity.

This model-class statement also allows a particular system to admit an accidental
representation. One degree of freedom is inconclusive because every invertible \(2\times2\) matrix satisfies
\(TJ T^\top=\det(T)J\). General coordinate mixing becomes directionally
identifiable only with at least two degrees of freedom.

For a nonlinear chart \(\vect y=\phi(\vect z)\), \(T\) is replaced pointwise by
the Jacobian \(D\phi\), producing a state-dependent Poisson tensor. Universal representation with fixed \(J\) still requires a constant
conformal-symplectic factor. In theory, a positive rescaling of
the entire vector field can remove a state-dependent positive scalar, but not
matrix-valued directional mixing. The clock used in \method{} below calibrates
predicted velocity during training.

\paragraph{Degenerate geometric objectives.}
Coordinate error has separate scale and null-space loopholes. If
\(\vect q'=\alpha\vect q\), chart-space MSE shrinks with \(\alpha^2\) even when
decoded physical error is unchanged. An observable probe from an oversized
phase state also leaves a null space in which arbitrary dynamics can reside.
These observations motivate direct observable coordinates and an exact phase
dimension.
\section{Method}

\begin{figure*}[t]
 \centering
 \includegraphics[width=\textwidth]{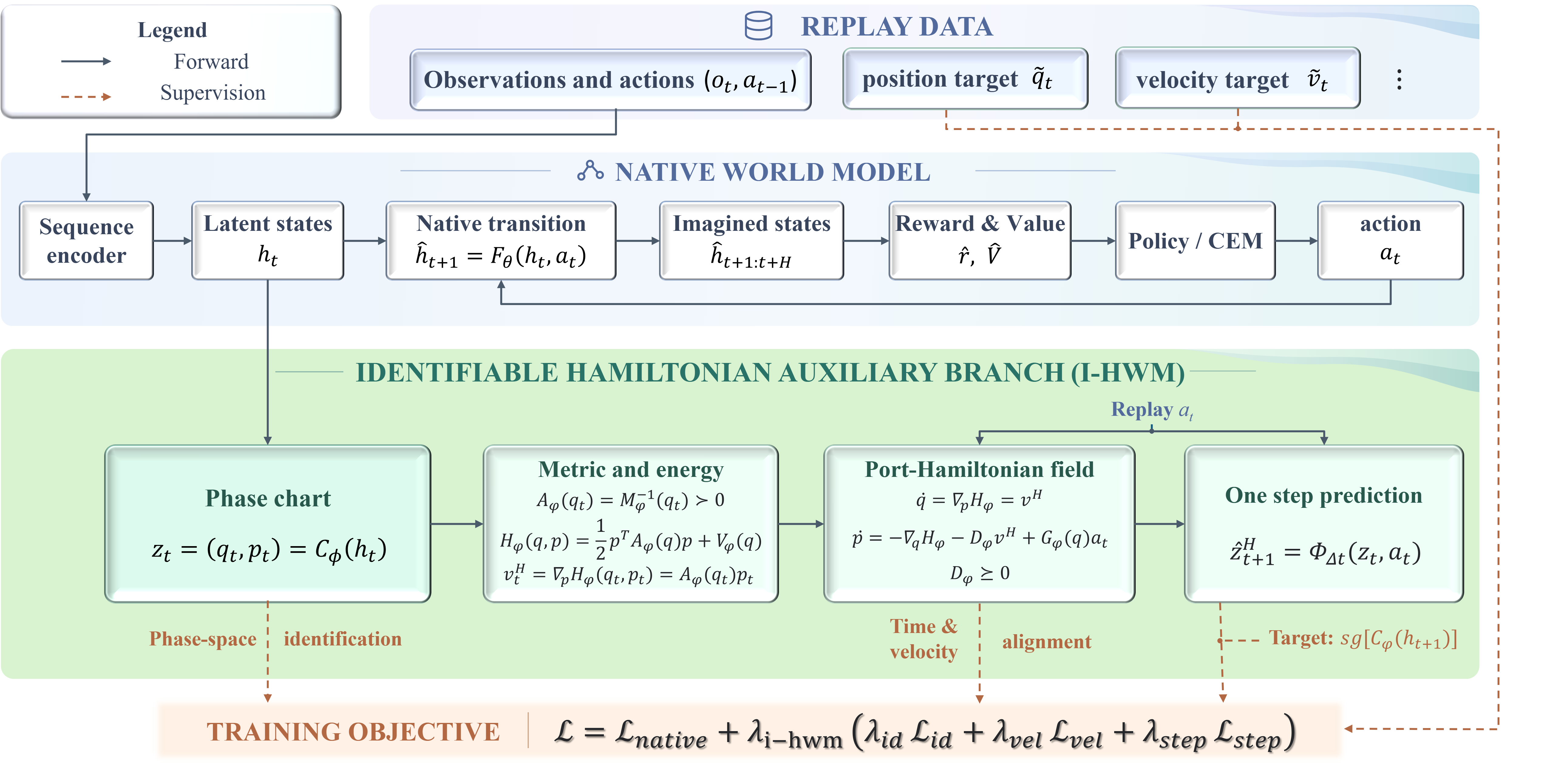}
 \caption{Two-path training in \method{}. The native world model supplies
 imagined states to the actor or planner (top). From the same replay window, an
 exact-dimensional chart anchored by configuration and velocity feeds a
 dissipative Hamiltonian field. The auxiliary losses train the coordinate head,
 physical networks, and connected backbone parameters (bottom).}
 \label{fig:method}
\end{figure*}

Figure~\ref{fig:method} summarizes the two-path construction. Let \(\vect h_t\)
be the world-model feature read by the physical coordinate head. The head
outputs \(\vect z_t=(\vect q_t,\vect p_t)=C_\phi(\vect h_t)\), with each
block matching the observable configuration dimension. The native
representation continues to support reconstruction, reward prediction, and
control. The I-HWM objective jointly trains the coordinate head, physical
networks, and connected backbone parameters.

Identification fixes the phase chart within the world-model representation.
Configuration, metric-dual momentum, and velocity anchor the chart to observed
motion, while the next replay feature supplies a one-step transition target.
The observable targets are standardized and stopped before use, and the momentum
and next-coordinate targets are also stopped. The remaining native state can
represent stochasticity and task context outside the phase chart.

\begin{figure*}[t]
 \centering
 \includegraphics[width=0.96\textwidth]{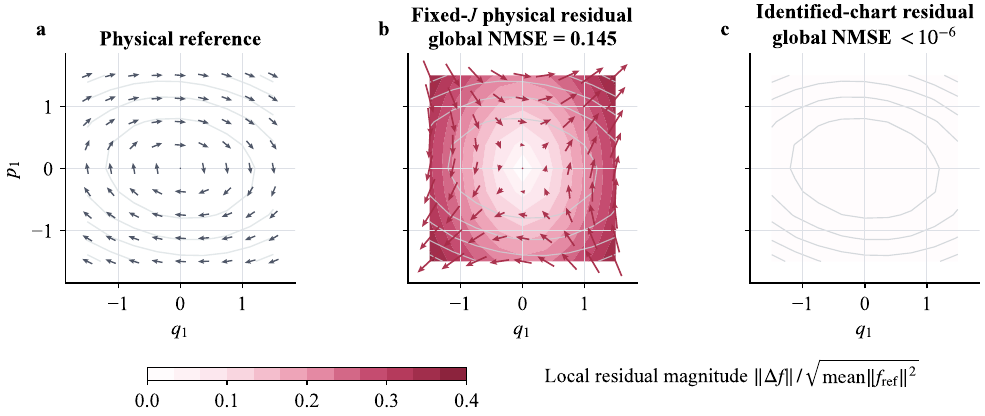}
 \caption{Coordinate identification restores the physical vector field on the
 \(q_1,p_1\) slice of a cross-coupled quadratic system under a general-linear
 chart. (a) Reference field. (b,c) Residuals
 \(\Delta f=f_{\mathrm{model}}-f_{\mathrm{ref}}\) share arrow and color scales,
 with color normalized by the reference-field RMS. Fixed \(J\) has global NMSE
 \(0.145\), while the identified chart is below \(10^{-6}\) over 8,192 samples.}
 \label{fig:field-recovery}
\end{figure*}

\subsection{Phase-Space Identification}
Let \(\widetilde{\vect q}_t\) and \(\widetilde{\vect v}_t\) be the
standardized, stopped configuration and velocity targets. Momentum is a
covector distinct from velocity. We parameterize a positive-definite inverse
mass \(A_\phi(\vect q)=M^{-1}_\phi(\vect q)\) and use
\begin{equation}
 \begin{aligned}
 H_\phi&=\tfrac12\vect p^\top A_\phi(\vect q)\vect p+V_\phi(\vect q),\\
 \vect v_t^H&=\nabla_{\vect p}H_\phi(\vect q_t,\vect p_t)
 =A_\phi(\vect q_t)\vect p_t.
 \end{aligned}
 \label{eq:metric-hamiltonian}
\end{equation}
Writing \(A_t=A_\phi(\vect q_t)\), the momentum target is the stopped,
ridge-regularized metric dual of observed velocity, clipped elementwise:
\begin{equation}
 \vect p_t^*=\sg\!\left[\operatorname{clip}\!\left(
 A_t^\top(A_tA_t^\top+\epsilon I)^{-1}\widetilde{\vect v}_t,
 -p_{\max},p_{\max}\right)\right].
 \label{eq:momentum-dual}
\end{equation}
Momentum is defined relative to the learned metric, with ridge regularization
shrinking the dual and clipping limiting extreme targets. For vectors, let
\(\ell_2(\vect x,\vect y)=\operatorname{MSE}(\vect x,\vect y)
=\mathbb E\|\vect x-\vect y\|_2^2\), averaging over samples. We use
\(\mathcal L_q=\ell_2(\vect q_t,\widetilde{\vect q}_t)\),
\(\mathcal L_p=\ell_2(\vect p_t,\vect p_t^*)\), and
\(\mathcal L_{\rm mag}=\ell_2(A_\phi(\vect q_t)\vect p_t,\widetilde{\vect v}_t)\).
The identification objective is
\begin{equation}
 \mathcal L_{\rm id}=a_q(s)\mathcal L_q+a_p(s)\mathcal L_p
 +a_v(s)\mathcal L_{\rm mag}.
 \label{eq:identification}
\end{equation}
The coefficients depend on the schedule step \(s\). The last term supervises
velocity magnitude directly, and \(a_p(s)\) includes the direct momentum
weight. The exact chart dimension removes the readout null
space exposed in Figure~\ref{fig:identifiability}. Stopping the momentum target
separates its coordinate role from optimization of the mass network.

\subsection{Port-Hamiltonian Field}
Actuation and dissipation enter through a port-Hamiltonian field
\begin{equation}
 \dot{\vect q}=\nabla_{\vect p}H_\phi,\qquad
 \dot{\vect p}=-\nabla_{\vect q}H_\phi-D_\phi\nabla_{\vect p}H_\phi
                  +G_\phi(\vect q)\vect a,
 \label{eq:port-hamiltonian}
\end{equation}
where \(D_\phi\succeq0\). The energy derivative separates supplied work from
dissipation.
The inverse mass is positive definite and damping is nonnegative by
construction, while \(G_\phi\) maps actions into momentum change. These constraints
fix the sign and energy roles of the three field components without constraining
the native transition outside the identified chart.

\subsection{Velocity Calibration}
The direction of a nearly stationary transition is ill conditioned. Let
\(r_t=\|\widetilde{\vect v}_t\|_2\) and let \(\bar r\) be its stopped
replay-batch mean. We weight the velocity loss by \(m_t=w_t\mathbf 1[w_t\geq 0.5]\), where
\(w_t=\min(1,r_t/\max(0.25\bar r,10^{-6}))^2\). For an active target velocity
\(\widetilde{\vect v}_t\), a stopped positive local clock
\begin{equation}
 \tau_t^*=\operatorname{clip}\!\left(
 \frac{\langle\vect v^H_t,\widetilde{\vect v}_t\rangle}
      {\|\vect v^H_t\|_2^2+\epsilon_v},\tau_{\min},\tau_{\max}\right)
 \label{eq:local-clock}
\end{equation}
calibrates predicted velocity against the observed target, with \(\epsilon_v\)
stabilizing the denominator. We minimize the weighted cosine error and
normalized clocked residual:
\begin{equation}
 \begin{aligned}
 \mathcal L_{\rm vel}=m_t\bigg[
  &\alpha_{\rm cos}\!\left(1-\cos(\vect v_t^H,\widetilde{\vect v}_t)\right)\\
  &+\beta_{\rm clk}\frac{\|\tau_t^*\vect v_t^H-\widetilde{\vect v}_t\|_2^2}
  {(\|\widetilde{\vect v}_t\|_2+\epsilon_v)^2}\bigg].
 \end{aligned}
 \label{eq:metric-velocity}
\end{equation}
The clock scales predicted velocity only in \(\mathcal L_{\rm vel}\). It does
not enter the momentum target or change the fixed integration step or the
actor's imagined time step. The nonnegative coefficients allow the
same velocity family to use both terms or only the clocked residual.

\subsection{One-Step Transition}
Let \(\Phi_{\Delta t}\) denote one integration step of
Equation~\ref{eq:port-hamiltonian} with fixed step size \(\Delta t\). Its
momentum and configuration updates follow the order
\begin{equation}
 \begin{aligned}
 (\vect q_t,\vect p_t)
 &\xrightarrow{\,p:\Delta t/2\,}(\vect q_t,\vect p_{t+\frac12})\\
 &\xrightarrow{\,q:\Delta t\,}
 (\widehat{\vect q}_{t+1}^{H},\vect p_{t+\frac12})\\
 &\xrightarrow{\,p:\Delta t/2\,}
 (\widehat{\vect q}_{t+1}^{H},\widehat{\vect p}_{t+1}^{H}).
 \end{aligned}
 \label{eq:split-step}
\end{equation}
The arrows update the indicated coordinate using the given step size. The
Hamiltonian prediction and its stopped next-coordinate target are
\begin{equation}
 \begin{aligned}
 \widehat{\vect z}_{t+1}^{H}
 &=\Phi_{\Delta t}(\vect z_t,\vect a_t),\\
 \mathcal L_{\rm step}
 &=\operatorname{MSE}\!\left(\widehat{\vect z}_{t+1}^{H},
 \sg[C_\phi(\vect h_{t+1})]\right).
 \end{aligned}
 \label{eq:one-step}
\end{equation}
The complete training objective is
\begin{equation}
 \begin{aligned}
 \mathcal L={}&\mathcal L_{\rm native}+\lambda_{\rm I\text{-}HWM}
 \bigl(\lambda_{\rm id}\mathcal L_{\rm id}
 +\lambda_{\rm vel}\mathcal L_{\rm vel}\\
 &+\lambda_{\rm step}\mathcal L_{\rm step}\bigr).
 \end{aligned}
 \label{eq:objective}
\end{equation}
The native actor, value, and planning objectives retain their original form.

\begin{algorithm}[t]
\caption{I-HWM Training Update}
\label{alg:training}
\begin{algorithmic}[1]
\REQUIRE Features \(\vect h_{1:T}\), targets \(\widetilde{\vect q}_{1:T},
\widetilde{\vect v}_{1:T}\), actions \(\vect a_{1:T-1}\), native loss
\(\mathcal L_{\rm native}\), and schedule step \(s\).
\STATE Set \(\vect z_t=(\vect q_t,\vect p_t)=C_\phi(\vect h_t)\).
\STATE Construct \(A_\phi(\vect q_t)=M^{-1}_\phi(\vect q_t)\).
\STATE Form, clip, and stop the metric-dual target \(\vect p_t^*\).
\STATE Compute \(\mathcal L_{\rm id}=a_q(s)\mathcal L_q+a_p(s)\mathcal L_p
+a_v(s)\mathcal L_{\rm mag}\).
\STATE Evaluate the action-driven, dissipative port-Hamiltonian field.
\STATE Compute the clocked velocity loss \(\mathcal L_{\rm vel}\).
\STATE Advance \(\vect p_{t+\frac12}\!\to\!\widehat{\vect q}_{t+1}^{H}
\!\to\!\widehat{\vect p}_{t+1}^{H}\) and compute \(\mathcal L_{\rm step}\)
from Eq.~\eqref{eq:one-step}.
\STATE Set \(\mathcal L_{\rm I\text{-}HWM}=\lambda_{\rm id}\mathcal L_{\rm id}
+\lambda_{\rm vel}\mathcal L_{\rm vel}+\lambda_{\rm step}\mathcal L_{\rm step}\).
\STATE Set \(\mathcal L=\mathcal L_{\rm native}+
\lambda_{\rm I\text{-}HWM}\mathcal L_{\rm I\text{-}HWM}\).
\STATE Backpropagate \(\mathcal L\) jointly and update the shared world-model
and I-HWM parameters.
\end{algorithmic}
\end{algorithm}

\section{Experiment Setup}

\subsection{Models}

In the linear and nonlinear systems, we fit a Hamiltonian field with fixed \(J\),
the same field with an optimal positive local clock, an unrestricted field, and
a Hamiltonian field in the identified phase chart. Complete
polynomial bases remove approximation error in the nonlinear suite, isolating
coordinate compatibility from function approximation. We then test the coordinate argument with finite neural networks
in three world-model architectures.
For the linear and nonlinear systems, we measure vector-field error after
mapping predictions back through the observation transform. This prevents a
compressed or rescaled chart from receiving credit for smaller errors in latent units.

DreamSAC \citep{tang2026dreamsac} is tested with an RSSM, its original
Hamiltonian implementation, and \method{}. The RSSM combines recurrent memory
with categorical stochastic factors. The original Hamiltonian
variant keeps this backbone but divides the stochastic factors into
\((q,p)\) halves, whereas \method{} extracts a physical-dimensional phase chart
from the recurrent state and leaves the remaining predictor free. TD-MPC2
\citep{hansen2024tdmpc2} is tested with its native latent dynamics and the same
identified field, without changing its trajectory optimizer.

GIT-STORM \citep{meo2024gitstorm} predicts categorical visual tokens with a
Transformer and trains a latent actor--critic. \method{} leaves these tokens
intact. Object positions and frame differences supply configuration and
velocity targets for the chart. The Hamiltonian field predicts the next phase while the
Transformer state predicts a bounded residual. Together, the three models test
identified Hamiltonian dynamics under latent policy learning, trajectory
optimization, and categorical visual prediction.
The auxiliary branch adds 3.65--4.09\% trainable parameters to Original HWM in
DreamSAC and 8.55--10.03\% to TD-MPC2.

\subsection{Datasets and Tasks}

The linear suite contains four two-degree-of-freedom quadratic systems, namely
an isotropic oscillator, an anisotropic oscillator, a configuration-coupled
system, and a phase-coupled system. Each is observed in canonical coordinates and under
symplectic, conformally symplectic, nonconformal scaling, general linear mixing,
and random partition transforms. A nonlinear suite contains Duffing,
coupled-quartic, H\'enon--Heiles, and position-dependent-kinetic Hamiltonians.
Training and test states are sampled independently, and vector-field predictions
are mapped back to physical coordinates before measurement.

DreamSAC and TD-MPC2 are evaluated on the DeepMind Control Suite
\citep{tassa2020dmcontrol}. Pendulum Swingup and Cartpole Swingup require an
underactuated pendulum or pole to be raised and stabilized. Reacher Easy moves a
two-link arm tip to a target, while Finger Spin accelerates and maintains rotation
of an unactuated object. Walker Walk requires sustained biped locomotion, and
Cheetah Run maximizes planar forward motion. DreamSAC is evaluated on all six
tasks. TD-MPC2 is evaluated on Cartpole, Reacher, Finger, and Walker, spanning
underactuation, manipulation, and locomotion in the planning-based codebase.

GIT-STORM is evaluated on Pong, Breakout, and Boxing from the Arcade Learning
Environment \citep{bellemare2013arcade}.

\subsection{Experimental Settings}

DreamSAC and TD-MPC2 train for 500k environment steps, with ten
evaluation episodes every 25k steps. Within each codebase, observations, action
repeat, optimization settings, evaluation schedule, and training horizon apply
to all methods. We report evaluation-return AUC divided by the training horizon
and mean return over the final five checkpoints. These measure learning
efficiency and late-training performance while retaining the task-return scale.
GIT-STORM trains online for 500k steps. Its AUC applies trapezoidal integration
to the returns of completed training episodes and divides by the step interval
between the first and last records. Its final-five statistic averages the
returns of the last five completed episodes.

We record one-step phase error, velocity cosine, transverse leakage,
parallel deficit, clocked residual, and coordinate error in DreamSAC and
TD-MPC2. For GIT-STORM, we report position and velocity MSE and velocity cosine.
The main experiments use the objective in
Eq.~\eqref{eq:objective}. The DreamSAC ablation compares phase-space models built on HamiltonianRSSM
with coordinate supervision.

\section{Main Results}

\subsection{Coordinate Analysis}

\paragraph{Coordinate dependence.}
Table~\ref{tab:coordinate} shows how chart choice affects the learned field.
Fixed \(J\) fits compatible charts to numerical precision, but its error rises
under general mixing and random partitioning. A positive local clock reduces
these errors, while the identified chart restores numerical precision. The
nonlinear suite follows the same pattern, with fixed-\(J\) errors of \(0.085\)
and \(0.283\) under general mixing and random partitioning. Complete bases fit
the valid Hamiltonian and unrestricted fields below \(10^{-6}\), isolating the
chart as the source of error. Figure~\ref{fig:field-recovery} shows how the
identified chart removes the structured residual on a cross-coupled system.

\begin{table}[t]
 \centering
 {
 \small
\begin{tabular}{lrrr}
  \toprule
  Method & Compatible & General & Random \\
  \midrule
  Fixed \(J\) & \(<10^{-6}\) & 0.141 & 0.201 \\
  + local clock & \(<10^{-6}\) & 0.098 & 0.144 \\
  Identified chart & \(<10^{-6}\) & \(<10^{-6}\) & \(<10^{-6}\) \\
  Unrestricted & \(<10^{-6}\) & \(<10^{-6}\) & \(<10^{-6}\) \\
  \bottomrule
\end{tabular}
 }
 \caption{Physical-coordinate vector-field NMSE on quadratic systems (lower is
 better). Rows test a fixed canonical operator, scalar time correction, phase
 chart identification, and an unrestricted field. Compatible charts combine
 canonical, symplectic, and conformally symplectic families. Each nontrivial
 column averages four systems and 12 transforms.}
 \label{tab:coordinate}
\end{table}

\paragraph{Degenerate objectives.}
The chart-contraction and null-space experiments show how latent losses can
hide physical errors. Contracting a chart by \(100\times\) lowers chart MSE
from \(6.19\times10^{-2}\) to \(6.19\times10^{-6}\) while physical MSE is
unchanged. Adding a null-space component of amplitude 2 to a four-dimensional
phase state leaves the two-dimensional observable tangent NMSE below \(10^{-30}\)
while adding field energy 4. Both cases motivate physical-coordinate evaluation
and phase-space anchoring.

\subsection{Transfer Across World-Model Architectures}

\begin{figure}[t]
 \centering
 \includegraphics[width=0.96\linewidth]{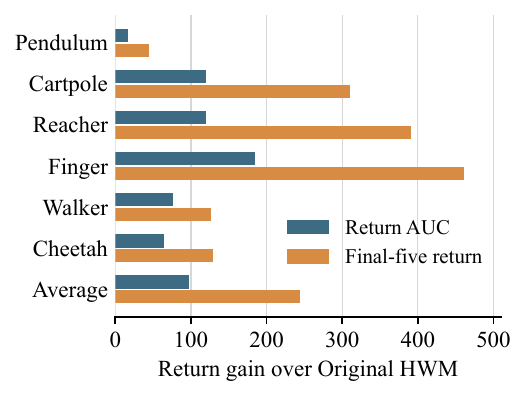}
 \caption{DreamSAC returns relative to Original HWM. Bars show
 \method{} minus Original HWM in return AUC and final-five return. Positive
 values favor I-HWM, and Avg. is the task macro-average.}
 \label{fig:control-effects}
\end{figure}

\paragraph{DreamSAC.}
In the latent-imagination setting, \method{} improves both learning efficiency
and late-training return over Original HWM on all six tasks
(Table~\ref{tab:dreamsac-main} and Figure~\ref{fig:control-effects}). On the
task macro-average, it recovers 75.86\% of the AUC gap and 77.32\% of the
final-five gap between Original HWM and RSSM. The gains also bring \method{}
above RSSM on both measures for Pendulum and Cartpole, and on final-five return
for Walker.

\begin{table}[t]
 \centering
 {
 \small
\begin{tabular}{@{}l@{\hspace{4pt}}r@{\hspace{4pt}}r@{\hspace{4pt}}r@{}}
  \toprule
 Task & RSSM & Orig. HWM & \method{} \\
  \midrule
% BEGIN GENERATED DREAMSAC_MAIN_ROWS
Pend. & 14.53/28.20 & 5.66/2.78 & 22.46/47.32 \\
  Cart. & 250.81/424.32 & 143.23/116.16 & 262.85/426.90 \\
  Reach. & 294.19/697.26 & 155.83/89.68 & 276.26/480.94 \\
  Finger & 370.63/683.06 & 40.48/18.54 & 225.68/479.44 \\
  Walker & 186.30/277.35 & 108.55/156.05 & 184.65/283.18 \\
  Cheetah & 153.59/280.01 & 49.19/114.33 & 112.99/243.22 \\
  \midrule
  Avg. & 211.68/398.37 & 83.82/82.92 & 180.82/326.83 \\
% END GENERATED DREAMSAC_MAIN_ROWS
  \multicolumn{4}{c}{\textbf{Recovered gap: 75.86\% AUC / 77.32\% final-five.}} \\
  \bottomrule
\end{tabular}
 }
 \caption{DreamSAC results with canonical-state observations. Cells report
 return AUC / final-five return, and Avg. is the task macro-average. The final row gives the average
 Original-HWM-to-RSSM gap recovered. Results are averaged over three seeds.}
 \label{tab:dreamsac-main}
\end{table}

\paragraph{TD-MPC2.}
The same phase-space objective also improves average return in the planning-based
model (Table~\ref{tab:tdmpc-main}). Relative to native TD-MPC2, the macro-average
rises from 805.14/871.15 to 822.64/888.62, corresponding to gains of 2.2\% in
AUC and 2.0\% in final-five return. Both measures improve on Cartpole, Reacher,
and Finger, while Walker scores are lower.

\begin{table}[t]
 \centering
 {
 \small
\begin{tabular}{lrr}
  \toprule
 Task & Base & \method{} \\
  \midrule
% BEGIN GENERATED TDMPC2_MAIN_ROWS
Cart. & 762.40/839.08 & 774.66/855.07 \\
  Reach. & 906.76/947.28 & 921.38/964.76 \\
  Finger & 621.49/720.40 & 693.31/757.58 \\
  Walker & 929.88/977.84 & 901.22/977.06 \\
  \midrule
  \textbf{Avg.} & \textbf{805.14/871.15} & \textbf{822.64/888.62} \\
% END GENERATED TDMPC2_MAIN_ROWS
  \bottomrule
\end{tabular}
 }
\caption{TD-MPC2 results with state observations.
 Each cell is return AUC / final-five return. The bold Avg. row is the unweighted task
 macro-average.}
 \label{tab:tdmpc-main}
\end{table}

\paragraph{GIT-STORM.}
In GIT-STORM, \method{} improves motion prediction averaged over training
and the three tasks. Position MSE falls from 0.045013 to
0.043040, velocity MSE falls from 0.030738 to 0.023429, and velocity cosine
rises from 0.3145 to 0.3460. Return AUC improves on Breakout and Pong, although
return outcomes vary across tasks (Table~\ref{tab:gitstorm-main}).

\begin{table}[t]
 \centering
 {
 \small
\begin{tabular}{lrr}
 \toprule
 Task & Native & \method{} \\
 \midrule
 Breakout & 2.6744/2.6 & 2.7787/2.4 \\
 Boxing & 2.7914/10.6 & 1.5665/3.6 \\
 Pong & -20.36/-20.00 & -20.299/-20.60 \\
 \bottomrule
\end{tabular}
 }
 \caption{GIT-STORM returns over 500k environment steps. Each cell reports
 AUC / final-five return from completed training episodes. Atari reward scales
 differ across tasks, so raw scores are not averaged.}
 \label{tab:gitstorm-main}
\end{table}

\subsection{Ablation Study}

\paragraph{Phase-space structure.}
Table~\ref{tab:ablation} compares \method{} with anchor-only training and an
unrestricted field. All three use HamiltonianRSSM, prior and KL terms, and
coordinate supervision. Anchor-only retains position and momentum
anchors and their velocity relation, without one-step prediction or separate
velocity calibration. The unrestricted field keeps the \method{} training
objectives and uses an MLP to predict dynamics. Each method trains for 500k
steps on the six DreamSAC tasks.

\begin{table}[t]
 \centering
 {
 \small
\begin{tabular}{@{}lrr@{}}
  \toprule
  Method & AUC & Final five \\
  \midrule
  Anchor-only & 182.59 & 295.10 \\
  Unrestricted field & 168.00 & 287.99 \\
  \method{} & 180.82 & 326.83 \\
  \bottomrule
\end{tabular}
 }
 \caption{DreamSAC phase-space structure ablation. Values are the mean AUC
 and final-five return across six tasks. All methods use HamiltonianRSSM,
 prior and KL terms, and coordinate supervision.}
 \label{tab:ablation}
\end{table}

The Hamiltonian field improves late-training return over the unrestricted
field with the same supervision and training objectives.
Compared with that field, \method{} raises mean AUC by 7.63\% and mean
final-five return by 13.49\%, with higher AUC on four tasks and higher final-five
return on all six. Compared with anchor-only training, it raises mean final-five
return by 10.75\% across all six tasks. Its mean AUC is 0.97\% lower, although
it improves on four tasks.

\section{Discussion and Limitations}

Anchoring the chart and calibrating velocity to observed motion makes Hamiltonian
structure interpretable. \method{} constrains smooth local dynamics while the
native state retains contacts and task context. Configuration and velocity, or
object motion for images, supervise training, while the actor, value model, and
planner are unchanged. The study covers three backbones. Whether other
architectures or physical dynamics models yield stronger gains remains open.

\section{Conclusion}

Applying a canonical Hamiltonian operator to an arbitrary latent split gives the
prior no stable mechanical meaning. We derived its coordinate-compatibility
condition and isolated scale and null-space degeneracies that evade common
losses. \method{} ties an exact-dimensional chart to observable motion and
calibrates velocity during training. In the linear and nonlinear experiments, the
identified chart recovers the physical field. In DreamSAC, \method{} improves
return over the original Hamiltonian model, while in TD-MPC2 it raises average
planning return. In GIT-STORM, the motion errors averaged over training and
three tasks are lower than those of the native model.

\section{Computational Resources}

We use NVIDIA A800-SXM4 GPUs with 80 GB of memory, dual Intel Xeon Platinum
8470 CPUs, and 1 TiB of system RAM, running Ubuntu 22.04.4. The software
environment is described in our repository. The project used approximately
1,800 A800-SXM4 GPU hours, including 400 hours for early exploration.

\section*{Ethical Statement}

The potential negative social impacts of our method are minor and align with
those typically associated with general AI technologies. We emphasize the
importance of fair and safe deployment of AI, including careful consideration
of training data and transparency about model capabilities and limitations.

We used AI to debug our code, and a large language model assisted with
grammatical refinement during the drafting of this manuscript.

\section*{Acknowledgments}
Boyao Yang was supported by the Beijing Natural Science Foundation
(Grant No. QY26434). Changshui Zhang was supported by Beijing Natural Science Foundation (Grant No. L258013).
Sen Cui acknowledges support from the Science and Technology Project of Beijing Municipal Science \& Technology Commission (Grant No. Z251100008125030).

% Keep figures and tables before the references, as in the original template.
\FloatBarrier
\bibliography{aaai2027}

% The appendix starts after the references and uses a single-column layout.
\clearpage
\onecolumn
\pagestyle{plain}
\thispagestyle{empty}
\vspace*{\fill}
\begin{center}
 {\fontsize{26}{31}\selectfont\bfseries Appendix\par}
\end{center}
\vspace{1.5cm}
\let\addcontentsline\appendixaddcontentsline
\setcounter{tocdepth}{2}
\begin{center}
\begin{minipage}{0.68\textwidth}
\tableofcontents
\end{minipage}
\end{center}
\vspace*{\fill}
\clearpage
\appendix
\setcounter{figure}{0}
\setcounter{table}{0}
\setcounter{equation}{0}
\renewcommand{\thefigure}{A\arabic{figure}}
\renewcommand{\thetable}{A\arabic{table}}
\renewcommand{\theequation}{A\arabic{equation}}
\section{Extended Analysis}

\subsection{Proof of Proposition 1}

Let \(A=TJT^\top\). If \(A=cJ\), then
\(A\nabla\widetilde H=J\nabla(c\widetilde H)\), which proves sufficiency.
For \(c>0\), the same factor can instead be absorbed into a positive change of
time.

For necessity, suppose \(A\nabla\widetilde H=J\nabla K\) for every
twice-differentiable \(\widetilde H\). Since \(J^{-1}=-J\),
\begin{equation}
 \nabla K=-JA\nabla\widetilde H=B\nabla\widetilde H,
 \qquad B=-JA.
 \label{eq:supp-gradient-map}
\end{equation}
The Jacobian of a gradient field is symmetric. Thus, \(BS\) must be symmetric
for every symmetric matrix \(S\) that can occur as the Hessian of
\(\widetilde H\). Taking \(S=I\) shows that \(B\) is symmetric. The remaining
condition is \(BS=SB\) for every symmetric \(S\). Any matrix that commutes with
every symmetric matrix is a scalar multiple of the identity. Hence \(B=cI\),
\(A=JB=cJ\), and invertibility of \(T\) gives \(c\ne0\).

\subsection{One Degree of Freedom}

For \(J_1=[\begin{smallmatrix}0&1\\-1&0\end{smallmatrix}]\), direct
multiplication gives
\begin{equation}
 TJ_1T^\top=\det(T)J_1
 \label{eq:supp-one-dof}
\end{equation}
for every invertible \(2\times2\) matrix \(T\). Thus, every linear chart in one
degree of freedom is conformally symplectic. Energy rescaling absorbs the signed
determinant, whereas a positive local clock requires \(\det(T)>0\). With two or
more degrees of freedom, symplectic planes may have different scale factors
that no single scalar can correct.

\subsection{Nonlinear Charts}

For a differentiable bijection \(\vect y=\phi(\vect z)\), the transformed
tensor is
\begin{equation}
 A(\vect y)=D\phi(\vect z)J D\phi(\vect z)^\top,
 \qquad \vect z=\phi^{-1}(\vect y).
 \label{eq:supp-nonlinear-tensor}
\end{equation}
Suppose \(A(\vect y)\nabla\widetilde H\) has a fixed-\(J\) Hamiltonian
representation for every local \(\widetilde H\). Choose a function whose
gradient vanishes at a point and whose Hessian is arbitrary. The linear proof
then gives \(-JA(\vect y)=c(\vect y)I\) at that point. Next, choose an arbitrary
linear \(\widetilde H\). Requiring the Jacobian of
\(c(\vect y)\nabla\widetilde H\) to be symmetric for every constant gradient
forces \(\nabla c=0\). A universal fixed-\(J\) representation therefore requires
\(A(\vect y)=cJ\) for a constant \(c\ne0\). If only trajectory direction is
compared, a positive local clock permits \(A(\vect y)=c(\vect y)J\) with
\(c(\vect y)>0\). It still cannot absorb a matrix-valued distortion.

\section{Evaluation Definitions}

Physical-system metrics are computed in physical coordinates. Return statistics
use episode-return records from training and evaluation.

\paragraph{Physical-coordinate field NMSE.}
For physical target \(\vect f_t\) and a prediction mapped through the inverse
observation chart, the system experiments report
\begin{equation}
 E_{\rm field}=\frac{\sum_t\|\widehat{\vect f}_t-\vect f_t\|_2^2}
 {\sum_t\|\vect f_t\|_2^2+\epsilon}.
 \label{eq:supp-field-nmse}
\end{equation}
This normalization removes the arbitrary scale of the observation chart.

\paragraph{Coordinate and transition errors.}
Configuration error is
\(E_q=\mathbb E\|\vect q_t-\widetilde{\vect q}_t\|^2\). Momentum error is
\(E_p=\mathbb E\|\vect p_t-\vect p_t^*\|^2\), with
\begin{equation}
 \begin{aligned}
 \vect p_t^*&=\sg\!\left[\operatorname{clip}\!\left(
 A_t^\top(A_tA_t^\top+\epsilon I)^{-1}\widetilde{\vect v}_t,
 -p_{\max},p_{\max}\right)\right],\\
 A_t&=A_\phi(\vect q_t).
 \end{aligned}
 \label{eq:supp-dual}
\end{equation}
The one-step phase error is the mean of configuration and momentum MSE after the
fixed-step update described in the main text. It is half the MSE of the
concatenated phase vector.

\paragraph{Velocity alignment.}
For \(\vect v_t^H=\nabla_{\vect p}H_\phi\) and target velocity
\(\widetilde{\vect v}_t\), the
reported cosine is
\begin{equation}
 C_v=\frac{\langle\vect v_t^H,\widetilde{\vect v}_t\rangle}
 {(\|\vect v_t^H\|_2+\epsilon_v)(\|\widetilde{\vect v}_t\|_2+\epsilon_v)}.
\end{equation}
The positive least-squares clock is
\begin{equation}
 \tau_t^*=\operatorname{clip}\!\left(
 \frac{\langle\vect v_t^H,\widetilde{\vect v}_t\rangle}
 {\|\vect v_t^H\|_2^2+\epsilon_v},\tau_{\min},\tau_{\max}\right),
\end{equation}
and its normalized residual is
\(
 \|\tau_t^*\vect v_t^H-\widetilde{\vect v}_t\|_2^2/
 (\|\widetilde{\vect v}_t\|_2+\epsilon_v)^2
\).
The activity weight in the main text suppresses this angular term near
stationary transitions.

\paragraph{Control return.}
If \(R_i\) is the mean return at checkpoint \(s_i\), return AUC over a common
horizon \(T\) is
\begin{equation}
 R_{\rm AUC}=\frac{1}{T}\sum_i
 \frac{R_i+R_{i+1}}{2}(s_{i+1}-s_i).
 \label{eq:supp-return-auc}
\end{equation}
Final-five return averages the last five checkpoint means. At each checkpoint,
the standard error equals the episode standard deviation divided by the square
root of the number of evaluation episodes. For GIT-STORM, AUC integrates
completed-episode returns with the trapezoidal rule and divides by the step
interval between the first and last records. Its final-five return averages the
last five completed episodes.

\section{Experiment Details}

\subsection{Systems and Coordinate Families}

The quadratic suite uses two-degree-of-freedom Hamiltonians
\(H(\vect z)=\tfrac12\vect z^\top K\vect z\) from four classes: isotropic,
anisotropic, configuration-coupled, and phase-coupled. Each system is observed
in its canonical chart and under 12 independently sampled transforms in every
nontrivial family. Symplectic transforms satisfy \(TJT^\top=J\), whereas
conformal transforms satisfy \(TJT^\top=cJ\). Nonconformal scales use different
positive factors across symplectic planes, and general transforms mix all
coordinates. Random partitions permute and mix the state before assigning its
two blocks.

The nonlinear suite contains Duffing, coupled-quartic, H\'enon--Heiles, and
position-dependent-kinetic Hamiltonians. The scalar Hamiltonian estimator uses
all monomials through degree four. The unrestricted vector-field estimator uses
all monomials through degree three. Both bases can express the physical target
in a valid chart. Residual errors therefore isolate coordinate mismatch from
optimization and basis capacity.

Before measurement, we map predicted fields through the inverse observation
chart. Tables~\ref{tab:quadratic-full} and~\ref{tab:nonlinear-full} report the
resulting error in physical coordinates.

\begin{table}[!htbp]
 \centering
 {\small
 \begin{tabular}{lrrrrrr}
  \toprule
  Method & Canon. & Sympl. & Conform. & Nonconf. & General & Random \\
  \midrule
  Fixed \(J\) & \(<10^{-6}\) & \(<10^{-6}\) & \(<10^{-6}\) & 0.016 & 0.141 & 0.201 \\
  \(J\) + clock & \(<10^{-6}\) & \(<10^{-6}\) & \(<10^{-6}\) & 0.016 & 0.098 & 0.144 \\
  Identified chart & \(<10^{-6}\) & \(<10^{-6}\) & \(<10^{-6}\) & \(<10^{-6}\) & \(<10^{-6}\) & \(<10^{-6}\) \\
  Unrestricted & \(<10^{-6}\) & \(<10^{-6}\) & \(<10^{-6}\) & \(<10^{-6}\) & \(<10^{-6}\) & \(<10^{-6}\) \\
  \bottomrule
 \end{tabular}}
 \caption{Physical-coordinate vector-field NMSE for the quadratic suite. Each
 nontrivial coordinate family averages four systems and 12 transforms.}
 \label{tab:quadratic-full}
\end{table}

\begin{table}[!htbp]
 \centering
 {\small
 \begin{tabular}{lrrrrrr}
  \toprule
  Method & Canon. & Sympl. & Conform. & Nonconf. & General & Random \\
  \midrule
  Fixed \(J\) & \(<10^{-6}\) & \(<10^{-6}\) & \(<10^{-6}\) & 0.001 & 0.085 & 0.283 \\
  \(J\) + clock & \(<10^{-6}\) & \(<10^{-6}\) & \(<10^{-6}\) & 0.001 & 0.061 & 0.228 \\
  Identified chart & \(<10^{-6}\) & \(<10^{-6}\) & \(<10^{-6}\) & \(<10^{-6}\) & \(<10^{-6}\) & \(<10^{-6}\) \\
  Unrestricted & \(<10^{-6}\) & \(<10^{-6}\) & \(<10^{-6}\) & \(<10^{-6}\) & \(<10^{-6}\) & \(<10^{-6}\) \\
  \bottomrule
 \end{tabular}}
 \caption{Physical-coordinate vector-field NMSE for nonlinear polynomial
 Hamiltonians. Complete polynomial bases make the comparison a coordinate test.}
 \label{tab:nonlinear-full}
\end{table}

\subsection{Scale and Null-Space Constructions}

Let \(e=\widehat{\vect z}-\vect z\) be a fixed physical prediction error and
multiply both compared chart coordinates by \(\alpha\). Chart-space MSE becomes
\(\alpha^2\|e\|^2\), whereas mapping the error back to physical coordinates
returns \(\|e\|^2\). The contraction example sets \(\alpha=0.01\). This reduces
chart MSE from \(6.19\times10^{-2}\) to \(6.19\times10^{-6}\), while physical
MSE remains unchanged.

For the null-space construction, let \(R\in\mathbb R^{2\times4}\) have
orthonormal rows and let \(N\) span its two-dimensional null space. For any
observable field \(\vect f\) and coefficient \(\vect u\), the lifted field
\begin{equation}
 \widehat{\vect f}_{\rm latent}=R^\top\vect f+N\vect u
 \label{eq:supp-null-field}
\end{equation}
satisfies \(R\widehat{\vect f}_{\rm latent}=\vect f\). The observable tangent
error remains unchanged, while hidden field energy grows with
\(\|\vect u\|^2\). I-HWM
reserves \(d\) configuration and \(d\) momentum coordinates for the physical
phase chart. Any additional predictive state remains outside this chart.

\subsection{Backbone Interface and Targets}

I-HWM connects observable motion to the representation used by a world model. A coordinate head maps backbone features to $\vect z_t=(\vect q_t,\vect p_t)=C_\phi(\vect h_t)$, with $\vect q_t,\vect p_t\in\mathbb R^d$. Observable configurations supervise $\vect q_t$, while observed velocities determine momentum targets through the learned inverse-mass matrix. The physical objective updates the coordinate head, physical networks, and backbone parameters connected to these features. Each backbone retains its control objective and inference procedure. Configuration and velocity are standardized over the batch and time dimensions.

Writing $A_t=M_\theta^{-1}(\vect q_t)$, the momentum target is
\[
\vect p_t^\star=\operatorname{sg}\!\left[
\operatorname{clip}\!\left(
A_t^\top(A_tA_t^\top+\epsilon I)^{-1}\widetilde{\vect v}_t,
-p_{\max},p_{\max}\right)\right].
\]
All three adapters use $\epsilon=0.01$ and elementwise clipping with $p_{\max}=1.5$. The target is recomputed from the current metric and detached during each update. Ridge regularization shrinks poorly conditioned components, and clipping bounds extreme targets. Momentum is therefore defined relative to the learned metric and these numerical conventions.

\subsection{Objective and Transition}

The physical model uses $H(\vect q,\vect p)=\tfrac12\vect p^\top M_\theta^{-1}(\vect q)\vect p+V_\theta(\vect q)$. Its configuration velocity is $\vect u_t=M_\theta^{-1}(\vect q_t)\vect p_t$. The momentum field combines the Hamiltonian force, nonnegative diagonal damping applied to $\vect u_t$, and an action-conditioned force. The transition uses the half-kick, full-drift, half-kick update, with an integration interval of $0.1$. The one-step target is the next learned phase state with its gradient stopped.

For vectors, $\operatorname{MSE}(\vect x,\vect y)=\mathbb E\|\vect x-\vect y\|_2^2$, averaging over samples, as in the main text. Define $\mathcal L_q=\operatorname{MSE}(\vect q,\widetilde{\vect q})$, $\mathcal L_p=\operatorname{MSE}(\vect p,\vect p^\star)$, and $\mathcal L_u=\operatorname{MSE}(\vect u,\widetilde{\vect v})$. The coordinate and momentum supervision is assembled as
\[
\mathcal L_{\rm anchor}
=\frac12\left[\mathcal L_q+
\frac12\left(\mathcal L_p+\eta^2\mathcal L_u\right)\right],
\qquad \eta=0.5.
\]
The unscaled auxiliary objective is
\[
\begin{aligned}
\mathcal L_{\rm aux}={}&\lambda_{\rm step}\mathcal L_{\rm step}
+\lambda_{\rm reg}\bigl[
\lambda_{\rm anchor}g_a(s)\mathcal L_{\rm anchor}\\
&+\lambda_p\mathcal L_p
+\lambda_{\rm vel}g_v(s)\mathcal L_{\rm vel}\bigr].
\end{aligned}
\]
The factors of $1/2$ arise from averaging the configuration and momentum blocks and the concatenated momentum--velocity targets. The schedules are $g_a(s)=\operatorname{clip}((s-1000)/3000,0,1)$ and $g_v(s)=\operatorname{clip}((s-8000)/4000,0,1)$, where $s$ is the environment-step counter.

Velocity calibration combines cosine alignment with a scaled velocity error. For each transition endpoint, the scale is
\[
\tau_t=\operatorname{sg}\!\left[
\operatorname{clip}\!\left(
\frac{\vect u_t^\top\widetilde{\vect v}_t}
{\|\vect u_t\|_2^2+10^{-6}},0.1,10\right)\right].
\]
To suppress unstable directional supervision near rest, its activity weight is $w_t=\min(1,r_t/\max(0.25\bar r,10^{-6}))^2$, where $r_t=\|\widetilde{\vect v}_t\|_2$ and $\bar r$ is its batch/time mean over valid transitions. Samples with $w_t<0.5$ receive zero velocity-calibration weight. For further implementation details, please refer to our code repository at \url{https://github.com/Stellaris167/I-HWM}.

\begin{table}[!htbp]
\centering
\small
\begin{tabular}{lccc}
\toprule
Setting & DreamSAC & TD-MPC2 & GIT-STORM \\
\midrule
Anchor coefficient $\lambda_{\rm anchor}$ & 0.05 & 0.05 & 0.05 \\
Additional momentum coefficient $\lambda_p$ & 0.10 & 0.10 & 0.10 \\
Velocity coefficient $\lambda_{\rm vel}$ & 0.001 & 0.001 & 0.001 \\
Regularization multiplier $\lambda_{\rm reg}$ & 2.0 & 2.0 & 2.0 \\
One-step coefficient $\lambda_{\rm step}$ & 1.0 & 1.0 & 1.0 \\
Cosine / scaled-error coefficients & 1.0 / 0.5 & 1.0 / 0.5 & 1.0 / 0.5 \\
External auxiliary coefficient $\lambda_{\rm aux}$ & 1.0 & 0.3 & 0.1 \\
\bottomrule
\end{tabular}
\caption{Coefficients of the shared I-HWM objective and its backbone-specific external weight. The training objective is $\mathcal L_{\rm backbone}+\lambda_{\rm aux}\mathcal L_{\rm aux}$. Internal coefficients refer to the loss assembly above.}
\label{tab:supp-settings}
\end{table}

\clearpage
\section{Additional Ablation Results}

\subsection{DreamSAC Structure Ablation}

Table~\ref{tab:ablation-tasks} gives the per-task returns for the phase-space
structure ablation. AUC summarizes return over the full training run, while
final-five is the mean return over the last five evaluations. All three models train for
500k environment steps, and the average weights the six tasks equally.

\begin{table}[H]
 \centering
 \begin{tabular}{lrrr}
  \toprule
  Task & Anchor-only & Unrestricted & \method{} \\
  \midrule
  Cartpole Swingup & 259.21/414.57 & 269.46/422.13 & 262.85/426.90 \\
  Walker Walk & 163.43/262.95 & 180.67/251.22 & 184.65/283.18 \\
  Reacher Easy & 320.95/425.74 & 213.25/355.46 & 276.26/480.94 \\
  Finger Spin & 240.65/450.08 & 224.60/465.80 & 225.68/479.44 \\
  Cheetah Run & 97.26/193.15 & 114.24/228.07 & 112.99/243.22 \\
  Pendulum Swingup & 14.05/24.12 & 5.75/5.26 & 22.46/47.32 \\
  \midrule
  Avg. & 182.59/295.10 & 168.00/287.99 & 180.82/326.83 \\
  \bottomrule
 \end{tabular}
 \caption{DreamSAC structure ablation by task. Each cell reports return AUC /
 final-five return, with higher values indicating better performance. Avg. is
 the task macro-average.}
 \label{tab:ablation-tasks}
\end{table}
\end{document}